\documentclass[letterpaper, 10 pt, conference]{ieeeconf}  

\IEEEoverridecommandlockouts                              

\usepackage[l2tabu,orthodox]{nag}

\usepackage{amssymb,amsfonts,amsmath,amscd}

\usepackage{bm}

\newcommand{\bbm}{\begin{bmatrix}}
\newcommand{\ebm}{\end{bmatrix}}

\usepackage[
    backend=biber,
    style=ieee,
    sorting=none,
    natbib=true,
    doi=false,
    isbn=false,
    url=false,
    eprint=false,
    maxcitenames=1,
    mincitenames=1
]{biblatex}

\DefineBibliographyStrings{english}{
    andothers = {\textit{et\addabbrvspace al\adddot}},
}

\usepackage[pdftex,colorlinks]{hyperref}

\usepackage[french,english,capitalize,nameinlink]{cleveref}
\crefname{figure}{Fig.}{Figs.}
\Crefname{figure}{Fig.}{Figs.}

\usepackage[printonlyused]{acronym}

\usepackage{siunitx}
\usepackage[all]{nowidow}

\usepackage[dvipsnames]{xcolor}

\usepackage{lipsum}

\usepackage{xspace} 

\usepackage[pdftex]{graphicx}

\usepackage{epstopdf}

\usepackage{import}

\graphicspath{{./latexGoodPractices/}}

\usepackage{booktabs}

\usepackage{tabularx}
\usepackage{multirow, multicol}

\usepackage{hyperref}
\usepackage[all]{hypcap}
\usepackage{cleveref}
\acrodef{SSWMR}{Skid-Steering Wheeled Mobile Robot}
\acrodef{ICR}{Instantaneous Center of Rotation}
\acrodef{IMU}{Inertial Measurement Unit}
\acrodef{EKF}{Extended Kalman Filter}

\title{\LARGE \bf
Characterization and Modeling of Tire Compliance Effects on the Heading Error of Heavy Skid-Steer Robots Turning in Place
}

\author{William Fecteau$^{1}$, Julien Lépine$^{2}$, Gerald Steinbauer-Wagner$^{3}$ and François Pomerleau$^{1}$
    \thanks{
        \raggedright$^{1}$ Northern Robotics Laboratory, Université Laval, Quebec, Canada.
    }
    \thanks{
        \raggedright$^{2}$ Department of Operations and Decision Systems, Université Laval, Québec, Canada
    }
    \thanks{
        \raggedright$^{3}$ Graz University of Technology, Graz, Austria
    }
}

\begin{document} 

\maketitle
\thispagestyle{empty}
\pagestyle{empty}

\begin{abstract}

A skid-steer robot backing onto a trailer hitch, docking at a charging station, or lining up with an orchard row must accurately aim at a target.
One advantage of a skid-steering vehicle is that it can reorient itself by turning in place. 
Off-road vehicles usually run on soft tires for traction on loose ground, yet still have to work on rigid ground during their mission.
On these rigid grounds, heavy vehicles will wind up their tires before reaching steady-state rotation. 
Then, releasing this rotation command will not bring the robot to rest instantly.
The wound-up tires drive the chassis backward like a spring and settle a few degrees off the target heading.
Usual memoryless friction laws, such as Coulomb, cannot reproduce this behavior because they have no state to carry a yaw reversal.
We propose a motion model that carries a single torsional friction state on the chassis yaw, a body-level LuGre model whose yaw moment depends on the elastic deformation stored during the turn rather than on the instantaneous yaw rate.
When isolating the tire dynamics on a \SI{590}{kg} vehicle, the model holds the heading error near \SI{1}{deg} for commanded yaw rates up to \SI{85}{deg/s}.
We then validate it on two other vehicles weighing \SI{60}{kg} and \SI{2600}{kg}.

\end{abstract}

\acresetall

\section{Introduction}
\label{sec:introduction}

Robot navigation tasks, such as logistics tasks, often decompose into smaller, well-defined subtasks. 
These subtasks frequently require precise positioning of the robot relative to a target object, for example, hitching a trailer~\citep{trailer}, changing lanes in an orchard~\citep{orchard}, or docking at a charging station~\citep{docking}. 
\acp{SSWMR} are well suited to these conditions, as they can rotate in place while also offering mechanical simplicity and large payload capacity~\citep{khanComprehensiveStudySkidsteer2020a}.
However, the underlying mechanics that enable these capabilities also make their motion difficult to model in general~\citep{mandowExperimentalKinematicsWheeled2007a}.
Without a dedicated steering mechanism, changes in heading are achieved through differential wheel velocities.
In-place rotation is the most extreme case where the wheels must slip laterally, inducing strongly nonlinear tire–ground interactions~\citep{tangDynamicModelingExperimental2020, salvi_online_2025}.
Beyond complicating modeling, this nonlinearity can also generate an additional, previously overlooked transient behavior on heavy platforms.

\begin{figure}[t]
	\centering
	\includegraphics[width=0.48\textwidth]{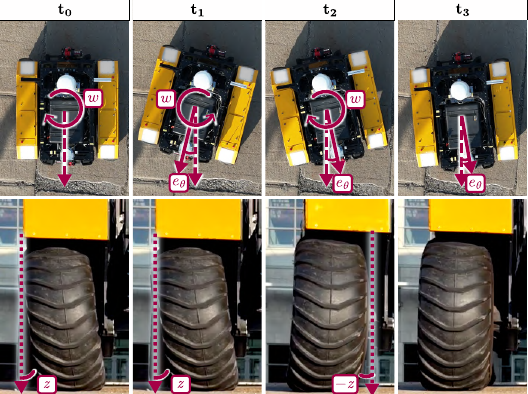}
	\caption{Transient yaw response of a heavy skid-steer robot after the release of an in-place yaw command.
    \emph{Top row:} Chassis yaw velocity~$\omega$ and heading error~$e_\theta$.
    \emph{Bottom row:} magnified tire deformation relative to the undeformed reference (dashed).
    At $t_0$, the rotation command is released while the tires are already deformed, acting as a loaded spring with displacement $z$. The tires slip laterally to dissipate the angular momentum.
    At $t_1$, the tires stop slipping and regain adhesion, driving the angular velocity to the other side as the spring unloads.
    At $t_2$, the tires now spring back the other way, which reverses the angular velocity again. 
    At $t_3$, the oscillations have damped out, and the vehicle reaches its resting configuration $e_\theta$ away from the expected orientation (dashed arrow).}
	\label{fig:intro}
\end{figure}

On heavy \acp{SSWMR}, compliance and high normal loads can lead to large tire deformation during in-place rotations, causing significant dynamic effects~\citep{niDynamicModellingExperimental2017}.
For instance, before a heavy \ac{SSWMR} starts turning, the tires first twist under the drive torque before their contact patches break away, a regime known as presliding \citep{kikuuweFixedstepFrictionSimulation2005}.
As shown in \cref{fig:intro}, this deformation persists throughout the rotation, storing elastic energy in the robot body.
When the rotation command stops, the vehicle gradually slows down as its angular momentum dissipates through tire–ground friction and component damping.
As angular velocity approaches zero, the tires regain adhesion and release the stored energy in the opposite direction, driving a transient reverse yaw motion.
This recoil grows with vehicle weight, tire compliance, and terrain rigidity, so it is strongest for compliant tires on rigid ground such as asphalt, where deformation concentrates in the tire rather than the terrain.
Despite this challenge, none of the usual friction models, as used by \citet{rabieeFrictionBasedKinematicModel2019a}, are able to capture this yaw transient because they retain no memory of the wind-up and simply react to instantaneous velocity.

To address this gap, we propose an approach based on a simplified LuGre friction model ~\citep{canudas1995lugre}, whose internal deflection state makes friction depend on accumulated deformation rather than on instantaneous velocity.
To ground the model, we collected a dataset of in-place rotation releases spanning several rotation velocities and robot platforms, recording the control commands alongside the free relative yaw from an \ac{IMU}.
We used this data to characterize the phenomenon, identify the model, and evaluate it.

Therefore, our contributions are twofold:
\begin{enumerate}
    \item A motion model for \ac{SSWMR}, predicting the error caused by elastic deformation stored during the turn;
    \item An experimental validation that the model holds for different weights of \acs{SSWMR}, from a few kilos to more than two tonnes.
\end{enumerate}

\section{Related Work}
\label{sec:related_work}

The challenge of addressing modeling of \ac{SSWMR} in-place rotations originates in the tire-ground interaction, which
\citet{khanComprehensiveStudySkidsteer2020a} identify as the principal obstacle to both modeling and orientation estimation for these platforms.
We organize prior work by how models treat this interaction, from kinematic formulations that fold it into geometry, through hybrid and dynamic models that reason about the underlying forces, to data-driven approaches that learn these interactions using machine learning.

\subsection{Kinematic Models}


A kinematic model maps wheel velocities directly to body velocity through geometry, without reasoning about the forces that produce the motion.
Slip is not derived from contact mechanics but folded into the geometry itself.
The \ac{ICR}-based formulation of \citet{mandowExperimentalKinematicsWheeled2007a} acts as a base model that relies on the boundedness of the \acp{ICR} of each tread, whose positions are acknowledged to be dynamics-dependent but are replaced by constants identified offline for a given terrain and speed range.
Later work refined this formulation along several lines.
For instance, \citet{dogruEstimationRotationalSpeeds2017} derived an equivalent wheelbase from vehicle geometry and center-of-mass location, giving the coefficient a physical interpretation.

Other works aim to improve prediction accuracy by integrating online measurements.
For example, \citet{yi_kinematic_2009} let the \acp{ICR} vary with the commanded velocity ratio, through a map fitted once offline.
The map is then used as a lateral-velocity constraint in an \ac{EKF} fusing wheel encoders and an \ac{IMU}.
\citet{pentzer_model-based_2014} instead made the \acp{ICR} coordinate states of an \ac{EKF} corrected by external position and heading, so they track terrain and load rather than the command.
They observed that the estimates remain clustered as long as the vehicle is operated with low dynamics.
This last condition is intrinsic to this family of models, since the \acp{ICR} stays meaningful only while centrifugal dynamics are negligible and slippage arises from steering alone~\citep{mandowExperimentalKinematicsWheeled2007a}.
Moreover, \citet{barilEvaluationSkidSteeringKinematic2020} demonstrated this empirically by evaluating five kinematic models on a \SI{590}{kg} \ac{SSWMR} over snow and concrete and finding that angular error grew nonlinearly with commanded angular velocity, beyond what any of the linear models could capture.

This family of models is therefore confined to the low-dynamics regime by their underlying hypotheses.
A filter supplied with inertial or external measurements can mitigate the resulting error once it has occurred, but the model itself cannot predict the nonlinear phenomena that appear outside that regime.
The reverse yaw transient studied in this work begins after the command has returned to zero.
These models make body velocity and related \acp{ICR} a function of the wheel speeds while neglecting the command history.

\subsection{Hybrid and Dynamic Models}


In contrast to kinematic models, models in this family consider the forces needed for motion.
\citet{seegmillerHighFidelityFastDynamic2016} frame the shift in terms of order, from first-order velocity-driven models to second-order force-driven ones that predict accelerations.
Not every model in this family commits fully to that second order, however.
\citet{rabieeFrictionBasedKinematicModel2019a}, for instance, propose a hybrid model whose contact forces are functions of slip ratio and slip angle, quantities undefined at zero rolling speed~\citep{romano2021unsteady}, which renders the formulation infeasible when stopping during an in-place rotation.
In contrast, \citet{niDynamicModellingExperimental2017} model the in-place rotation itself, with a tire model built for the large lateral deformation that pivoting causes.
The tread carries a stiffness but no memory, since its deflection follows the instantaneous slip, so the stored deformation disappears with the motion that produced it.
Low inflation pressure, the condition that makes a tire compliant enough to wind up, is treated by \citet{tangDynamicModelingExperimental2020}, but on soft terrain and in steady-state turning, with transients named as future work.
In the tracked-vehicle literature, \citet{maclaurinSkidSteeringModel2011} include both the weight transfer and the pivot turn, predicting the steering effort of a heavy tracked vehicle from an empirical force-slip curve, but solve it only for steady state.
Moreover, \citet{ozdemirNewContactSlip2017} carry a contact history, computing track forces from contact displacement rather than velocity, which is what keeps their model well posed at zero track speed. That history sets only the magnitude of a force still aimed against the instantaneous slip, so the model settles rather than reverses. The model can represent in-place rotation in principle but neglects the recoil we address.

In each of these formulations, the resisting force is aimed against a velocity that exists at that instant. Such a force can only take energy out of the motion, and the deflection it produces disappears with the velocity that caused it.
None of them carries the opposite, a deformation that outlives the motion and pushes the chassis back once the wheels have stopped.

\subsection{Data-Driven Models}


Data-driven approaches alleviate the need to explicitly model wheel-ground interactions by training a motion predictor on collected data instead.
This does not preclude analytical structure, since many data-driven models still use physics-based components as inductive bias.

Such a predictor is only as good as the data behind it.
To that end, \citet{barilDRIVEDatadrivenRobot2024} propose a protocol that samples the command space at random, stepping between draws in a way that excites the very release transients we study.
Transients are retained only to fit a lag at the wheel level, while regressing body slip over the steady-state windows alone.
Building on this protocol, \citet{samson2025drive} fold the transient away entirely, summarizing each command by the steady-state slip it produces.

The learned component can then sit at different levels of the model, from a residual correction to a fully learned motion model.
The lightest is a residual on a nominal model, the route taken by \citet{trivediProbabilisticMotionModel2024}, who regress the error of a dynamic unicycle on the current body velocities and command.
That input carries no trace of the preceding rotation.
The motion history the model does keep serves only to weigh terrain candidates.
Rather than learning a residual, \citet{salvi_online_2025} enumerate the candidate dynamics beforehand and select among a fixed set of traction modes online.
Rest under a zero command is an equilibrium for every mode in that set, so none can drive the chassis backward once the yaw rate has decayed.
At the opposite extreme, \citet{shahna_anti-slip_2025} drop the model altogether for a \SI{4836}{kg} machine, treating slippage as a bounded disturbance rejected by an adaptive law.
That law acts on the velocity of each side, leaving it blind to a yaw error appearing while both sides already track their zero command.

A stronger inductive bias places the learned component inside the tire model rather than around it, as \citet{djeumou2025drift} do by keeping the single-track rigid-body equations and the saturating shape of the tire curve, then letting a network fill in the coefficients they cannot write down.
Their zero-shot transfer to full-size cars illustrates the potential benefit of retaining known physical structure while learning the quantities that are difficult to model analytically.
The substrate they choose, however, expresses tire forces through slip angle and slip ratio, quantities undefined at zero rolling speed~\citep{romano2021unsteady}.
For in-place rotation, that substrate is missing, and supplying it is what would allow a learned component to be added on top.

Across all three groups, the transient is either discarded, summarized away, or selected from a fixed menu.
None of these approaches carries a state that can wind up under a command and release once it stops.
We supply that state with an internal tire deflection that stores elastic energy during the turn and releases it at rest, predicting the resulting heading error.

\section{Methodology}
\label{sec:methodology}

On a heavy \ac{SSWMR}, the drive torque first winds the tires up like springs instead of sliding them, a regime known as presliding displacement.
The wind-up is sustained throughout the rotation, and releasing the command lets the stored energy drive the chassis backward, leaving a heading error.
Anticipating it requires friction with memory, since a memoryless law cannot reverse the yaw rate once the command is already zero.
In this section, we introduce the single-contact friction law carrying this memory, lump the four contacts into one torsional yaw state, and present the three candidate models the paper evaluates.

\subsection{Friction Models}
\label{sec:friction_models}

The simplest friction model is the Coulomb friction force, which opposes the sliding velocity with a magnitude proportional to the normal load,
\begin{equation}
    F_C = \mu_C N, \qquad F = -F_C \operatorname{sign}(v),
    \label{eq:coulomb}
\end{equation}
where $F_C$ is the Coulomb friction magnitude, $\mu_C$ is the Coulomb friction coefficient, $N$ is the normal load, and $\operatorname{sign}(v)$ gives the direction of the sliding velocity.
This model is memoryless, meaning it depends only on instantaneous velocity, not on state history. Therefore, it cannot represent the tire elastic deflection the contact undergoes before gross sliding begins.

The Dahl model \citep{dahl1976solid} addresses this limitation by describing how the friction force evolves with displacement rather than velocity alone. It represents the contact between the surfaces by a flexible sliding bristle,
\begin{equation}
    \frac{dF}{dt} = \sigma_0 v \left( 1 - \frac{F}{F_C} \operatorname{sign}(v) \right),
    \label{eq:dahl}
\end{equation}
where $\sigma_0$ is the bristle stiffness.
Note that the original formulation is written $\frac{dF}{dx}$, but we applied the chain-rule to write with time instead of displacement.
The Dahl model captures presliding displacement, but dissipates energy only through rate-independent Coulomb friction.

For that, the LuGre model ~\citep{canudas1995lugre} introduces an internal state $z$ that represents the average elastic deflection of the contact,
\begin{equation}
    \frac{dz}{dt} = v - \frac{\sigma_0 |v|}{g(v)}\, z,
    \label{eq:lugre-state}
\end{equation}
\begin{equation}
    F = \sigma_0 z + \sigma_1 \frac{dz}{dt} + \sigma_2 v,
    \label{eq:lugre-force}
\end{equation}
where $\sigma_0$ is the bristle stiffness, $\sigma_1$ is the micro-damping coefficient, $\sigma_2$ is the viscous friction coefficient and $g(v)$ is the velocity-dependent friction level.
In the original LuGre formulation, $g(v)$ is the Stribeck curve, which captures the transition between static and kinetic friction at low velocity. 

Here, we select $g(v)=F_C$ because in the stopping yaw transient, the robot traverses the low-velocity regime only briefly at the end. This choice discards the static-friction peak, which is negligible here since the maneuver is governed by the release of stored presliding energy rather than by breakaway stiction.

The dissipation absent from the Dahl model comes from the $\sigma_1 \frac{dz}{dt}$ term, which damps the presliding oscillation, and the $\sigma_2 v$ term, which removes energy through viscous friction.
With our choice of $g(v)$, LuGre is identical to Dahl except for those two dissipation terms.

\subsection{Body-Level Simplification}

\begin{figure}[htbp]
	\centering
	\includegraphics[width=1.0\linewidth]{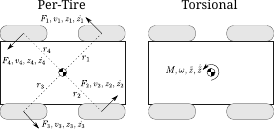}
	\caption{
    \emph{Left}, the per-tire formulation, where each wheel $i$ slips at velocity $v_i$ and produces
    a contact friction force $F_i$ that can be modeled with an internal deflection state $z_i$ and rate $\dot{z}_i$, acting at a
    moment arm $r_i$ from the center of mass.
    \emph{Right}, the proposed torsional formulation, where the four contacts are lumped into a
    single yaw friction state, with total moment $M$, body yaw rate $\omega$, lumped torsional
    deflection $\tilde{z}$, and rate $\dot{\tilde{z}}$.
    }
	\label{fig:theory}
\end{figure}

The models above are stated for a single contact along one linear axis, but a skid-steer robot turns by exploiting the tangential friction at each wheel, as seen in \cref{fig:theory}.
Each wheel $i$ slips against the ground and produces a contact friction force $F_i$ acting at a moment arm $r_i$ from the robot's center of mass.
The total moment $M$ about the vertical axis is the sum of these per-wheel contributions,
\begin{equation}
    M = \sum_i r_i F_i.
    \label{eq:body-moment}
\end{equation}
When the drive torque is stopped, $M$ is the only moment acting against the vehicle rotation,
\begin{equation}
    J \frac{d\omega}{dt} = -M,
    \label{eq:chassis}
\end{equation}
where $J$ is the yaw inertia of the vehicle and $\frac{d\omega}{dt}$ is its angular acceleration.

This body-level simplification applies to every friction law described in \cref{sec:friction_models}, since it only changes the sliding velocity to a yaw rate and the force to a moment. When the vehicle has identical tires, and the center of mass sits near the middle of the vehicle and coincides with the center of rotation, the four contact forces reach similar magnitudes and the contacts can be treated as one. This simplification reduces the model's number of parameters. It reduces the state variables to a single vector for the whole vehicle and removes the four moment arms. Rather than identifying and integrating the states of every contact, we then fit a single friction model directly at the body level, similar to \citet{walterssonPlanarFrictionModeling2024}.
This simplification has limitations: it assumes identical tires and homogeneous ground, places the center of rotation at the center of mass, and neglects normal-load transfer during turning.

\subsection{Candidate Models}
\label{sec:candidates}

We evaluate the torsional form of three candidate models, one per law, differing only in how they produce the yaw moment.
\begin{itemize}
    \item \textbf{Torsional Coulomb baseline}: the body-level Coulomb law, following
    \begin{equation}
        M = \tilde{M}_C \operatorname{sign}(\omega),
        \label{eq:simple}
    \end{equation}
    where $\tilde{M}_C$ is the Coulomb friction moment and $\omega$ is the body yaw rate.

    \item \textbf{Torsional Dahl model}: friction with memory but no dissipation, such that
    \begin{equation}
        M = \tilde{\sigma}_0 \tilde{z},
        \label{eq:dahl-moment}
    \end{equation}
    where  $\tilde{\sigma}_0$ is bristle torsional stiffness and $\tilde{z}$ is the angular elastic deflection. 

    \item \textbf{Torsional LuGre model}: same memory as Dahl, but with the added dissipation terms, with 
    \begin{equation}
         \frac{d\tilde{z}}{dt} = \omega - \frac{\tilde{\sigma}_0 |\omega|}{\tilde{M}_C}\tilde{z},
        \label{eq:body-lugre}
    \end{equation}
    \begin{equation}
        M = \tilde{\sigma}_0 \tilde{z} + \tilde{\sigma}_1 \frac{d\tilde{z}}{dt} + \tilde{\sigma}_2 \omega,
        \label{eq:dv}
    \end{equation}
    where $\tilde{\sigma}_0$, $\tilde{\sigma}_1$, and $\tilde{\sigma}_2$ are the corresponding lumped torsional parameters.
\end{itemize}

Each model forms an initial value problem posed at the release instant, with $t=0$ the release instant, $\omega_0$ the initial angular velocity, and $\tilde{z}_0$ the initial bristle wind-up. 
Integrating \cref{eq:body-lugre,eq:chassis} from these conditions fully determines each trajectory, and since no input drives the system, what the model predicts is a free response. 

\begin{figure*}[htbp]
	\centering
	\includegraphics[width=\textwidth]{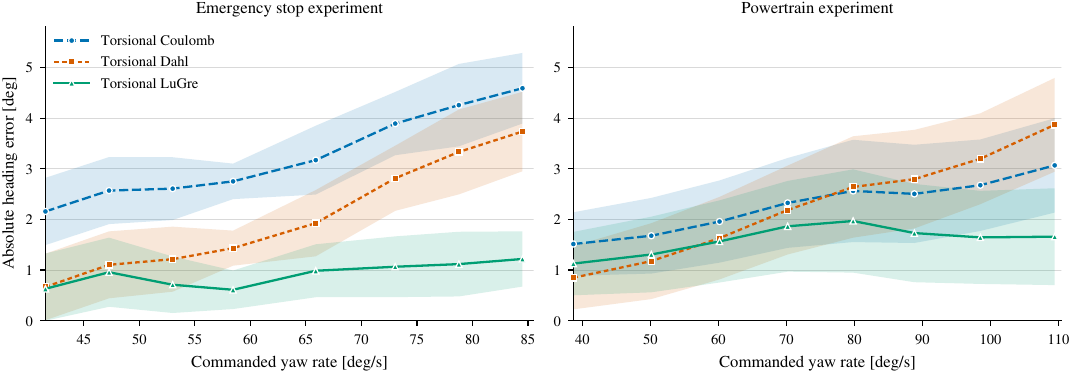}
	\caption{
    Absolute heading error against the commanded yaw rate. \emph{Left}: Emergency stop experiment, where the motor current is cut at release, and the yaw transient comes from the tire--ground contact alone.
    \emph{Right}: Powertrain experiment, where the drivetrain ramps down through the release.
    Markers depict the mean error while bands represent one standard deviation.
    }
	\label{fig:heading_error}
\end{figure*}

\section{Results}
\label{sec:results}

In this section, we evaluate the three candidate models using a recorded dataset of in-place turns on a heavy \ac{SSWMR}.
The first part describes the robotics platform, the data recording protocol, and the metric the models are scored on.
We then run the same protocol twice, releasing the turn with an emergency stop to isolate the tire contribution, then with the zero yaw-rate command a deployed robot actually issues.
A last experiment repeats the released turn on two further \acp{SSWMR}.

\subsection{Experimental Setup}

We evaluate the model candidates on data collected with the Clearpath Warthog, a \SI{590}{kg} \ac{SSWMR} equipped with a VN-100 \ac{IMU} sampled at \SI{200}{Hz}.
We conducted all experiments on flat, rigid ground with the tire pressure set to \SI{35}{kPa}.
We rely on the \ac{IMU}'s gyroscope as the sole sensor for the yaw rate and treat the chassis as a rigid body.
We estimate the gyroscope bias from a stationary interval recorded at the start of each experiment and subtract it from the measurements.
To collect a trial, the vehicle is commanded to rotate in place until it reaches a steady yaw rate, after which the commanded rotation is released, and the yaw rates of the free response are recorded over a fixed time horizon $T$.
Repeating this protocol multiple times across a range of commanded yaw rates builds a dataset for offline evaluation.

The models are identified by nonlinear least squares on the whole dataset, yielding a parameter vector $\hat{\mathbf{p}}$,
\begin{equation}
\hat{\mathbf{p}} = \arg\min_{\mathbf{p}} \sum_{j} \sum_{k=1}^{K_j} \Bigl( \hat{\omega}_{j,k}(\mathbf{p}) - \omega_{j,k} \Bigr)^2.
\label{eq:fit}
\end{equation}
Here, we index trials by $j$.
Each trial is discretized, yielding $K_j$ steps separated by $\Delta t$.
A prediction $\hat{\omega}_{j,k}(\mathbf{p})$ is computed at each step matching the recorded yaw rate $\omega_{j,k}$. The parameter vector contains a varying number of parameters, depending on the model. We have $[\tilde{M}_C]$, $[\tilde{\sigma}_0, \tilde{M}_C, \tilde{z}_0]$, and $[\tilde{\sigma}_0, \tilde{\sigma}_1, \tilde{\sigma}_2, \tilde{M}_C, \tilde{z}_0]$ for the Torsional Coulomb, Dahl, and LuGre models, respectively.

We select absolute heading error as the performance metric because it directly reflects the error a controller must compensate for during precise turning :
\begin{equation}
e_{\theta,j}(\mathbf{p}) = \left|\, \sum_{k=1}^{K_j} \Bigl( \hat{\omega}_{j,k}(\mathbf{p}) - \omega_{j,k} \Bigr)\, \Delta t \,\right|.
\label{eq:heading-error}
\end{equation}
By summing the residuals before taking the absolute value, we isolate the final heading error the model fails to account for.

\subsection{Validation Under Isolated Tire Dynamics}

The presented models attribute the yaw transient to the tires alone, but on most vehicles, the powertrain does not stop acting immediately when a command is released.
A constant delay usually exists between releasing the command and the motor current dropping to zero.
Therefore, the recorded response mixes the tire dynamics we want to model with unwanted external effects from powertrain and actuator delays.
To avoid these unwanted effects and only isolate the tire dynamics, we repeat the protocol described above with a single change.
Once the yaw rate has settled, instead of releasing the rotation command, an operator triggers the emergency stop, which cuts power to the motors and locks the wheels. 
With the emergency stop, the system lag and powertrain effects are removed from the recordings.
In the recording, we sweep commanded angular velocities from \SI{40}{deg/s} to \SI{85}{deg/s}. 
We set the lower bound at \SI{40}{deg/s} because below that the Warthog stays in the presliding regime. 
We limit the upper bound because an abrupt stop places high stress on the drivetrain.

We repeated each sampled velocity ten times to capture uncertainty in the release process. \Cref{fig:heading_error}-\emph{Left} shows the mean heading errors obtained.
The Torsional Coulomb baseline leaves the largest residual at every commanded rate, and that residual grows steadily across the sweep.
This phenomenon is expected, since its moment is memoryless and its yaw rate decays monotonically to zero. A model on the Coulomb level cannot represent the complex recoil behavior.
The Torsional Dahl model includes a deflection state, which lets it match the data at the low end of the sweep. Nevertheless, the moment is purely elastic, and the released energy dissipates too slowly, which is indicated by the growing error with increasing velocity. It rings transiently instead of settling quickly.
Only the Torsional LuGre model keeps the error near \SI{1}{deg} across the whole sweep and becomes significantly better than Torsional Dahl beyond \SI{60}{deg/s}.
Since Dahl and LuGre differ only in the micro-damping term and the viscous terms, this suggests that these dissipation terms are necessary to model the yaw transient properly.

\subsection{Validation with Powertrain in the Loop}

Even if the LuGre model works well when triggering the emergency stop, this is not a usable motion in the field as it does not capture the system lag and powertrain effects.
We therefore run a second experiment in which we let the powertrain ramp down gradually instead of cutting power instantly.
This tests whether the model still holds with the powertrain in the loop. 
To account for the resulting system lag, we explicitly model the actuator delay with a simple dead-time constant, identified separately for each model.
We also repeat the sweep with ten trials per velocity, sampled from \SI{40}{deg/s} to \SI{115}{deg/s}.
Because the gradual ramp places less strain on the drivetrain, we could reach higher speeds than in the emergency-stop experiment.

With the powertrain in the loop, the margin between the different models shrinks, as seen in \cref{fig:heading_error}-\emph{Right}. 
The remaining motor torque holds the tires back, so less recoil reaches the chassis than with the emergency stop experiment.
The Torsional Coulomb and Torsional Dahl models only improve when there is less recoil left for them to miss.
So their errors rise steadily with the commanded yaw rate.
The Torsional LuGre error instead grows only up to \SI{80}{deg/s}, then plateaus.

We attribute this plateau to a powertrain effect.
Below \SI{80}{deg/s}, we see two distinct recoil cycles with roughly the same amplitude, as can be seen in the Warthog data at \cref{fig:generalization}. 
At these velocities, tire slide matters less, and the motor still holds some torque during the first recoil.
Then, the current drops to zero and releases completely, driving a second recoil.
Above \SI{80}{deg/s}, tire slide matters more and lasts about \SI{0.4}{s}. So no driving torque remains by the time the vehicle stops sliding, leaving a single full recoil.
Beyond this velocity, the LuGre model properly predicts the single recoil and the error levels off.

\subsection{Generalization Experiment}

\begin{figure}[htbp]
	\centering
	\includegraphics[width=0.48\textwidth]{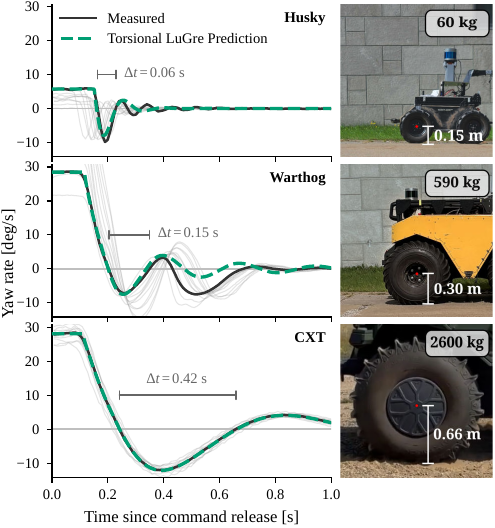}
	\caption{
    Released in-place turn on three \acp{SSWMR} spanning two orders of magnitude in mass, at the closest commanded yaw rates the three platforms have in common. 
    The model is identified independently on each. 
    The plateau before the fall is actuator delay, and $\Delta t$ is the duration of the first recoil.
    The recoil is not specific to the Warthog; it grows with mass and tire size.
    }
	\label{fig:generalization}
\end{figure}

To generalize the finding, we repeated the powertrain experiment on two other \acp{SSWMR}, a \SI{60}{kg} Husky and a \SI{2600}{kg} CXT, spanning two orders of magnitude in mass.
All three platforms have a recoil after the release, as shown in \cref{fig:generalization}.
We matched the commanded yaw rate across platforms as closely as the vehicles allowed, but the Husky was severely speed-limited compared to the Warthog or the CXT.

What changes significantly across the three vehicles is not the recoil depth, but its duration.
The recoil lasts $\Delta t=$\SI{0.06}{s} on the Husky, $\Delta t=$\SI{0.15}{s} on the Warthog, and $\Delta t=$\SI{0.42}{s} on the CXT.
Therefore, the heading error grows with mass and tire compliance because the duration of the recoil gets longer.
The recoil duration is a property of the vehicle, not of the command.
The release rate sets how deep the recoil is, and the vehicle properties set how long it lasts.
When the wind-up and the yaw rate are small, the nonlinear term of \cref{eq:body-lugre} is a product of two small quantities and vanishes, so $\frac{d\tilde{z}}{dt}$ reduces to $\omega$.
Then, the model becomes a torsional mass-spring-damper of inertia $J$, stiffness $\tilde{\sigma}_0$ and damping set by $\tilde{\sigma}_1$ and $\tilde{\sigma}_2$.
Then, the undamped natural frequency represents the ratio between vehicle tire stiffness and inertia,
\begin{equation}
    f_n = \frac{1}{2 \pi}\sqrt{\tilde{\sigma}_0 / J}.
\end{equation}
A heavier vehicle raises $J$ and a softer tire lowers $\tilde{\sigma}_0$, and both stretch that half cycle. 
The identified undamped natural frequency falls from \SI{7.6}{Hz} on the Husky to \SI{3.7}{Hz} on the Warthog and \SI{1.2}{Hz} on the CXT.
Therefore, vehicle mass and tire compliance contribute to the heading error through a single identified quantity $f_n$.

\section{Conclusion}
\label{sec:conclusion}

In this work, we showed that heavy \acp{SSWMR} incur a heading error every time they turn in place.
The tires wind up like torsional springs during the turn, then release once the command stops, driving the chassis in the opposite yaw direction.
We modeled, identified, and evaluated this transient, and showed that a single torsional friction state carried on the chassis yaw is enough to reproduce it.
When the tires act alone, with the motor current cut instantly, the Torsional LuGre model keeps the mean heading error near \SI{1}{deg} across the full commanded range, while the Coulomb and purely elastic friction laws both degrade as angular velocity grows.
Letting the motor current slowly decay, as in normal operation, splits the transient into two distinct recoils on a half-tonne robot during low-speed operation.
Therefore, powertrain models also contribute to this yaw transient. %
Finally, we measured the same transient on three platforms spanning two orders of magnitude in mass.
Across the three platforms, the initial yaw rate sets how deep the recoil is, and the vehicle inertia and tire stiffness set how long it lasts, through a single identified natural frequency.

The single-state body-level formulation opens two natural extensions.
The current model lumps the contacts around a centered mass, and carrying a full inertia matrix would extend it to platforms with an offset payload.
Interestingly, on the \SI{2600}{kg} robot, the recoil was strong enough to push the chassis and generate a linear position error.
Generalizing the state and the inertia in three dimensions would cover both. 

\section{Acknowledgments}
This research was supported by Defence Research and Development Canada (DRDC) within the CRYOTIC research program. The authors would like to thank Zachary Schmidt for his help collecting the experimental data with the CXT.

Generative AI (Claude, Anthropic) was used to assist in generating the plotting code for the data-driven result figures; the underlying data, analysis, and figure content were recorded, produced, and verified by the authors.

\printbibliography

\end{document}